# Imitating Human Mouse Movement with Diffusion Models, Action Chunking and Noise Control

Shichang Wang, Yesenia Ruiz, Moayed Daneshyari
Department of Computer Science
California State University, East Bay
Hayward, CA, USA

***Abstract*—Pearce *et al.* showed that diffusion models make strong behavior-cloning policies because they keep the variety of human behavior. We re-implement their method in a new domain, human mouse movement, using the SapiMouse dataset and closed-loop point-and-click play. Our reproduction confirms their finding: a 20-step diffusion policy reaches 98.7 percent of targets with a human-like speed profile, while an mean squared error (MSE) policy produces movements that are too straight and too short, which a learned detector identifies almost perfectly. The diffusion cursor does jitter though it reverses direction about five times more often than people. We test three remedies: a clean-action-clipped sampler that removes a degenerate first reverse step, action chunking (predict 8 moves, execute 4), and a parameter that controls the noise re-injected at each reverse step. Lowering the noise removes the jitter but makes movements too straight and too slow, and a learned human-vs-AI detector spots them more easily, a concrete case of Goodhart's law. Chunking lowers detectability on average at every noise level, and in every seed at low noise. Our final method, selected on validation users, combines the clipped sampler with chunking at the paper's noise level. On held-out test users it lowers the detector area under the curve (AUC) from 0.905 to 0.889 (five seeds, lower in every seed), straightens paths, and needs four times fewer network calls per frame. All methods remain detectable (AUC of at least 0.88), which leaves clear room for future work.**

## I. Introduction

Many interactive systems need artificial agents that do not just succeed at a task but behave the way people do. Game studios use human-like bots to fill matches and to play-test levels, and researchers use them to study how people act. The opposite need exists as well: websites and anti-cheat systems must tell human users from automated scripts, often from nothing more than how the mouse moves [1], [2], [3]. Both sides depend on one question: how can a model reproduce the *full distribution* of human behavior, and not only its average?

Behavior cloning (BC) learns a policy directly from recorded human observation–action pairs. Its simplest form regresses the action with a mean-squared-error (MSE) loss, which returns the average of all actions seen in a situation. When people choose between different actions (for example, passing an obstacle on the left or on the right), that average can be an action nobody takes. Pearce *et al.* [4] showed that denoising diffusion models [5] avoid this problem: a diffusion policy samples actions from the learned conditional distribution $p(a \mid o)$, keeps all of its modes, and produced the most human-like behavior in a simulated kitchen and in the video game Counter-Strike.

In this project we re-implement the method of [4] in a new, low-dimensional setting: **human mouse movement**. Using the SapiMouse dataset [6], we train policies that move a cursor to a target, one 16 ms frame at a time, and let them play closed-loop. The reproduction works: the diffusion policy reaches targets with a human-like speed profile, while the MSE policy averages modes, draws over-straight paths and, in one of five training seeds, stalls before most targets. It also exposes a visible flaw: the diffusion cursor *jitters*, reversing direction almost twice per movement, about five times as often as people.

Our contribution is a careful study of this flaw and of three remedies: (i) a clipped sampler that removes a numerically degenerate first reverse step of the short 20-step schedule; (ii) **action chunking** [7], [8], which predicts several future moves at once; and (iii) a **noise-level knob** that controls how much noise is re-injected at each reverse step, from the DDPM default $\sigma^2 = \beta$, which we treat as the paper's setting, down to the posterior variance $\tilde{\beta}$ [5]. Because a single statistic can be gamed, we judge human-likeness with distribution distances against held-out users, a human-vs-human noise floor, and a learned human-vs-AI **detector** used as a classifier two-sample test [9]. All choices are made on validation users and the test users are used once.

## II. Literature Review

### *A. Behavior Cloning and the Multimodality Problem*

Behavior cloning (BC) treats imitation as supervised learning on recorded observation-action pairs. Pomerleau's ALVINN [10] is the classic example: a small network learned to steer a vehicle by mapping road images to a human driver's steering. Continuous-action BC is usually trained with mean squared error (MSE), which works only if each observation has one correct action. When people in the same situation sometimes go left and sometimes right, the MSE solution is their average, an action nobody takes [4]. A cloned policy also runs closed-loop, so its small mistakes lead to unfamiliar states and errors compound [11]. Mouse data from many users has both problems.

### *B. Explicit Multimodal Policies*

The simplest multimodal policy discretises each action dimension into bins and treats BC as classification; Pearce and Zhu did this for mouse aiming in Counter-Strike [12]. Bins limit precision, and predicting each dimension separately ignores how the dimensions co-vary [4]. Behavior Transformers (BeT) [13] cluster the full action vector with k-means, classify the cluster, and regress a continuous offset from its center, but the number of clusters must be chosen. Mixture density networks [14] output the weights, means and variances of a Gaussian mixture with a fixed number of components. Implicit BC [15] learns an energy function over observation-action pairs and selects actions by minimizing it; it often beats MSE and mixture-density policies but needs an optimization loop at inference.

### *C. Diffusion Models*

Diffusion models learn to reverse a gradual noising process [16]. DDPM [5] trains a network to predict the added noise; to generate, it starts from Gaussian noise and removes a little noise at each of T steps, re-injecting fresh noise with variance $\sigma_t^2$ at every step except the last. Ho et al. tried $\sigma_t^2 = \beta_t$ and the posterior variance $\sigma_t^2 = \tilde{\beta}_t$, called them the two extremes, and found similar image quality. Nichol and Dhariwal [17] introduced the cosine schedule, which clips $\beta_t$ at 0.999 near the end of the process, and learned the variance as an interpolation between $\beta_t$ and $\tilde{\beta}_t$. They noted that the two differ mainly in the last few denoising steps and that the choice matters less as T grows. DDIM [18] adds a parameter $\eta$ that scales the injected noise from zero (deterministic) to the DDPM posterior variance. Classifier-free guidance (CFG) [19] trains one network with and without the condition and, when sampling, extrapolates toward the conditional prediction, trading diversity for prompt fidelity.

### *D. Diffusion for Decision Making*

Diffuser [20] denoises whole state-action trajectories and uses guidance to steer them toward high reward. Pearce et al. [4], the paper we reproduce, instead diffuse one action at a time from the current observation, keeping the agent closed-loop. In a robot kitchen and in Counter-Strike, their diffusion policies achieved the best task scores and were generally closest to the human data under Wasserstein metrics. They propose two samplers that favor likely actions: Diffusion-X runs extra denoising iterations at the final step, and Diffusion-KDE draws many samples and keeps the one a kernel density estimate rates most likely. They also find that CFG hurts imitation: it favors actions distinctive to an observation over common ones, so rare human choices are over-sampled. The noise $\sigma$ is treated as a fixed schedule parameter, and the authors list correlations across timesteps as unsolved; in Counter-Strike they also evaluate Wasserstein distances on 1–2 s action sequences. Two later robotics papers predict action sequences. Diffusion Policy [7] denoises a block of future actions, executes the first part, then re-plans (receding-horizon control), arguing that independent per-step sampling can switch modes between steps and cause jitter. ACT [8] trains a transformer as a conditional VAE that predicts action chunks, shortening the effective horizon and limiting compounding error.

### *E. Human-Like Agents in Games*

Pearce and Zhu [12] trained a Counter-Strike: Global Offensive agent from screen pixels using BC on millions of frames of human play scraped from public servers. It matched the game's medium-difficulty built-in bot while playing more like a human, with map coverage closer to human players' under an earth mover's distance. Pearce et al. [4] reuse this environment.

### *F. Mouse Dynamics, Authentication and Bot Detection*

Mouse movement is an established behavioral biometric: Ahmed and Traore [1] verified users from mouse statistics with false acceptance and rejection rates near 2.5%. The SapiMouse dataset [6], used in this project, was released by Antal et al. for both user authentication and bot detection. It holds a roughly three-minute and a one-minute session from each of 120 users, and the authors' CNN reached an authentication AUC of 0.94 from 15 s of raw movement. Gianvecchio et al. [21] passively monitored players' input actions in World of Warcraft and used a neural network to separate bots from humans. BeCAPTCHA-Mouse [2] generated synthetic trajectories with heuristics and a GAN, trained a detector on real and synthetic data, and caught highly realistic bots from a single trajectory with about 93% accuracy. In industry, Valve presented at GDC 2018 a deep-learning anti-cheat system for CS:GO, reported in the press as VACnet, that flags cheaters from recorded gameplay without client-side instrumentation [3].

### *G. Evaluating Generative Models and Human-Likeness*

The Wasserstein-1 (earth mover's) distance [22] measures how much probability mass must move, and how far, to turn one distribution into another. For a one-dimensional statistic it is the area between the two cumulative distribution functions, so it is cheap and stays in the statistic's units; [4] and [12] both use such distances. Per-statistic distances can miss joint patterns, so, in the spirit of the detectors above, we also use a classifier two-sample test (C2ST) [9]: a classifier is trained to tell real from generated samples and scored on held-out data, where chance-level performance means no detectable difference. Lopez-Paz and Oquab recommended this test for evaluating generative models with intractable likelihoods. We report AUC, so 0.5 means indistinguishable.

### *H. Positioning of This Work*

We reproduce the observation-to-action diffusion policy of Pearce et al. [4] on a new, low-dimensional domain, human mouse movement from SapiMouse [6], where the action distribution can be inspected directly. We then study two choices these papers leave implicit: how much noise the sampler re-injects at each reverse step ($\sigma_t^2 = \beta_t$ versus $\tilde{\beta}_t$ and values in between [5], [17], [18]), and whether predicting and executing action chunks [7], [8] reduces jitter, judged with Wasserstein distances and a learned human-versus-AI detector [9].

## III. ORIGINAL MODEL

### *A. Behavior Cloning as Conditional Generation*

BC treats imitation as supervised learning on pairs $(o, a)$ of observations and human actions. Pearce *et al.* [4] argue that the policy should model the whole conditional distribution $p(a \mid o)$ because human data are multimodal, and they use a diffusion model as the generator. In the forward process a clean action $a$ is mixed with Gaussian noise $z \sim \mathrm{N}(0, I)$ according to a schedule $\bar{\alpha}_\tau$, $\tau = 1 \ldots T$:

$$\mathrm{a}_\tau = \sqrt{\bar{\alpha}_\tau}\, \mathrm{a} + \sqrt{1 - \bar{\alpha}_\tau}\, \mathrm{z} \tag{1}$$

A network $\varepsilon_\theta(o, a_\tau, \tau)$ is trained to recover the noise:

$$L(\theta) = E \, \| \, \varepsilon_\theta(o, a_\tau, \tau) - z \, \|^2 \tag{2}$$

and actions are sampled by starting from $a_T \sim N(0, I)$ and applying the reverse step [5]

$$a_{\tau-1} = \frac{1}{\sqrt{\alpha_\tau}} \, (a_\tau - \beta\tau \, \varepsilon_\theta \, / \, \sqrt{1 - \bar{\alpha}_\tau}) + \sigma_\tau \, z \tag{3}$$

with $\beta_\tau = 1 - \alpha_\tau$. The observation enters only as a conditioning input; no reward or environment model is used.

### *B. Architecture and Samplers of the Paper*

The paper [4] compares three denoiser architectures (a basic MLP, an “MLP Sieve” that embeds the observation, action and step separately, and a Transformer) and three samplers. **Diffusion BC** is the standard sampler of (3) with $\sigma_\tau^2 = \beta_\tau$. **Diffusion-X** runs extra denoising iterations at the final, noise-free step to push samples toward high-likelihood regions, and **Diffusion-KDE** draws many samples and keeps the one with the highest kernel density. The paper also shows that classifier-free guidance [19] hurts imitation, because it favors actions that are specific to an observation, so less common human actions are sampled too often. In the Counter-Strike experiment it used $T = 20$ denoising steps to keep sampling fast enough for real-time play.

### *C. Our Re-implementation on Mouse Movement*

**Data.** SapiMouse [6] contains mouse recordings from 120 users who clicked on targets shown on screen; 119 of them have a three-minute session, which we use. We cut each recording into point-and-click movements (from the end of one click to the next button press; at least 10 samples and 30 px; no pause over 500 ms; 150–1500 ms long) and resample every movement to one frame per 16 ms. Users are split by sorted file order into 88 training users (12,886 movements), 10 validation users (1,436) and 21 test users (2,842); no user appears in two splits.

**Observation and action.** The observation $o$ has six numbers: the vector from the cursor to the target and the two previous moves, which give the policy its current velocity. The action $a$ is the cursor move in the next frame (two numbers). Both are standardized with training-set statistics.

**Policies.** The MSE baseline is an MLP (6–256–256–2). The diffusion denoiser is an MLP with three hidden layers of 256 units and SiLU activations; its input is the noisy action, the observation and a learned 16-dimensional embedding of the step $\tau$, concatenated. This is the paper's “Basic MLP” design; its stronger “MLP Sieve” is larger and embeds each input separately. We use $T = 20$ and the cosine schedule [17]; the loss is (2). Each diffusion model is trained for 15,000 Adam steps (batch 1024, learning rate $10^{-3}$), the MSE model for 3,000 steps.

**Closed-loop play.** Each policy receives a start and a target taken from a held-out human movement. At every frame it observes $o$, samples a move, and moves the cursor. A move may not exceed the human 99.5th-percentile move per frame, and the cursor stays on a $2560 \times 1440$ screen. A movement *arrives* when the cursor is within 10 px of the target; play stops after 120 frames (about 2 s).

## IV. PROPOSED IMPROVEMENTS

The reproduced diffusion policy reaches its targets, but its paths wobble. We consider two explanations. The first is the one suggested by the paper's own limitations: each frame's action is sampled independently, so consecutive frames “roll their own dice” and do not share a plan. The second is the sampler itself: every reverse step (3) re-injects fresh noise of variance $\sigma_\tau^2$, and with only 20 steps and the cosine schedule the late steps have large $\beta_\tau$. We designed one remedy for each explanation, plus a fix that both need.

### *A. Clipped Sampler*

The cosine schedule clips its largest $\beta$ to 0.999, so at the first reverse step $\alpha_T \approx 0.001$ and any error in $\varepsilon_\theta$ is multiplied by about $1/\sqrt{\alpha_T} \approx 30$ in (3). We rewrite the reverse step in its equivalent posterior form: first predict the clean action

$$\hat{a}_0 = (a_\tau - \sqrt{1 - \bar{\alpha}_\tau} \, \varepsilon_\theta) \, / \, \sqrt{\bar{\alpha}_\tau}, \;\; \hat{a}_0 \leftarrow \text{clip}(\hat{a}_0, -c, c) \tag{4}$$

then take the DDPM posterior mean between $\hat{a}_0$ and $a_\tau$ [5]. With $c = 5$ standard deviations (about the human maximum move per frame) the clip is active almost only at the first step. Without the clip this sampler is algebraically identical to (3); we verified that both give the same samples. Clipping the predicted clean sample is a standard practice in DDPM code bases and in Diffusion Policy [7].

### *B. Action Chunking*

Action chunking [8] predicts a short sequence of future actions instead of one. Our chunk model has the same network, but its action is the next $H = 8$ moves (16 numbers, zero-padded after the click). In closed loop it samples a plan of 8 moves, executes the first $E$ of them, then observes again and re-plans, as in the receding-horizon scheme of Diffusion Policy [7]. We write this as “chunk 8/$E$” and test $E \in \{1, 4, 8\}$. Moves inside one plan come from one sample, so they are coherent by construction.

### *C. Noise-Level Knob*

DDPM allows two standard choices for the reverse-step variance [5]: $\sigma_\tau^2 = \beta_\tau$, the DDPM default, and the posterior variance $\tilde{\beta}_\tau = \beta_\tau(1 - \bar{\alpha}_{\tau-1})/(1 - \bar{\alpha}_\tau)$, which is always smaller. Rather than picking one, we interpolate

$$\sigma_\tau^2 = \tilde{\beta}_\tau + \lambda \, (\beta_\tau - \tilde{\beta}_\tau), \;\; \lambda \in \{0, 0.25, 0.5, 1\} \tag{5}$$

so that $\lambda = 0$ is the least noisy sampler and $\lambda = 1$ the default. The paper states only that $\sigma$ follows the $\beta$ schedule, so we treat the default $\lambda = 1$ as the paper's setting. $\lambda$ plays the role of a sampling temperature, but it changes only the noise added during denoising, not the learned model.

### *D. A Learned Detector as the Judge*

Lower noise could make paths less jittery while making them unrealistically straight or slow. To avoid optimizing one number (Goodhart's law), we add an overall judge in the spirit of the classifier two-sample test [9]. For every method we train a small MLP detector (two hidden layers of 64) to separate AI movements from human movements that share the same start and target. Its inputs are 61 features: the path rotated and scaled to a unit movement and sampled at 16 points (32 coordinates), the normalized speed profile at 16 points, and 13 summary statistics (duration, distance, straightness, peak and mean speed, time to peak speed, reversals, mean and maximum acceleration, lateral deviation, the fraction of near-still frames, and the start and end speeds). We report the held-out ROC-AUC over two folds: 0.5 means the detector cannot tell the AI from people, and 1.0 means it always can. This detector is also the “shield” side of our original project idea.

## V. Experimental Setup

**Methods.** We compare 13 methods fixed in advance: MSE; the paper's Diffusion BC and Diffusion-X ($M = 8$ extra steps, the paper's kitchen setting; it used 16 for Counter-Strike) with the original sampler; Diffusion BC with the clipped sampler; per-frame diffusion with $\lambda \in \{0.5, 0.25, 0\}$; chunk 8/4 with $\lambda \in \{1, 0.5, 0.25, 0\}$; and chunk 8/1 and 8/8 with $\lambda = 0.25$. Every method uses the same trained models: for each of 5 training seeds we train one MSE, one per-frame and one chunk model.

**Fair comparison with people.** The AI stops at 10 px, but a human recording continues to the click and includes the last few pixels of correction. We therefore cut human paths at their first entry within 10 px of the target. AI movements that never arrive are cut at their closest approach and are kept in every statistic, so that failures cannot hide.

**Statistics.** For each movement we compute straightness (straight-line distance divided by path length), duration, the number of **reversals** (consecutive moves longer than 2 px that turn by more than 90°, on positions rounded to whole pixels as real cursors are), peak speed and the normalized speed profile. Each statistic of an AI method is compared with the same split's humans by the Wasserstein-1 distance $W$. Two random halves of the human movements give a **noise floor**: a gap below the floor is a tie.

**Protocol.** All design decisions were made on the validation users. Before looking at test data we fixed one selection rule: the final method is the one with the lowest mean detector AUC on validation users. The test users were evaluated once, for all 13 methods and 5 seeds. We report mean ± standard deviation over seeds.

## VI. Results

Table I summarizes the test users (5 training seeds). For reference, test humans have median straightness 0.923, median duration 512 ms, 0.34 reversals per movement and a median peak speed of 80.3 px per frame. Two random halves of the human movements give a detector AUC of 0.499, as expected for indistinguishable sets, and a duration distance of 11 ms. In Table I, *Rev.* is the mean number of reversals per movement, $W_{dur}$ the Wasserstein distance of durations in ms, and *Peak* the median peak speed in px per frame.

TABLE I. Test-user results, mean over 5 seeds (AUC: mean ± population std over seeds). * = method selected on validation users

| Method | AUC ↓ | Arrive | Rev. | $W_{dur}$ | Peak |
|---|---|---|---|---|---|
| MSE | 1.000±0.000 | 0.83 | 0.01 | 96 | 54.1 |
| Diffusion BC [4] | 0.905±0.008 | 0.99 | 1.72 | 183 | 78.5 |
| Diffusion-X [4] | 0.976±0.005 | 0.93 | 0.80 | 400 | 75.1 |
| DBC + clip | 0.898±0.008 | 0.99 | 1.16 | 146 | 73.7 |
| per-frame $\lambda=0.5$ | 0.898±0.006 | 1.00 | 0.56 | 79 | 66.2 |
| per-frame $\lambda=0.25$ | 0.916±0.005 | 1.00 | 0.35 | 59 | 63.4 |
| per-frame $\lambda=0$ | 0.945±0.005 | 1.00 | 0.22 | 63 | 60.5 |
| chunk 8/4 $\lambda=1$ * | 0.889±0.005 | 1.00 | 1.07 | 98 | 62.3 |
| chunk 8/4 $\lambda=0.5$ | 0.885±0.004 | 1.00 | 0.59 | 56 | 60.1 |
| chunk 8/4 $\lambda=0.25$ | 0.898±0.004 | 1.00 | 0.42 | 40 | 57.8 |
| chunk 8/4 $\lambda=0$ | 0.915±0.005 | 1.00 | 0.29 | 26 | 57.0 |
| chunk 8/1 $\lambda=0.25$ | 0.920±0.012 | 0.99 | 0.58 | 92 | 58.3 |
| chunk 8/8 $\lambda=0.25$ | 0.899±0.002 | 1.00 | 0.41 | 44 | 58.9 |
| *human (floor)* | 0.499 | — | 0.34 | 11 | 80.3 |

### A. Reproduction: Diffusion Beats MSE

The MSE policy shows the failure that motivates [4]. Its paths (Fig. 1) are almost perfectly straight (median straightness 0.977), too short (435 ms) and too slow at their peak (54.1 px per frame), and its mean speed profile is far from the human one (Fig. 2). Its arrival rate also depends on the seed (83% ± 33%): in one of five seeds the averaged action stalls before most targets. The detector separates MSE from people almost perfectly (AUC above 0.999 in every seed).

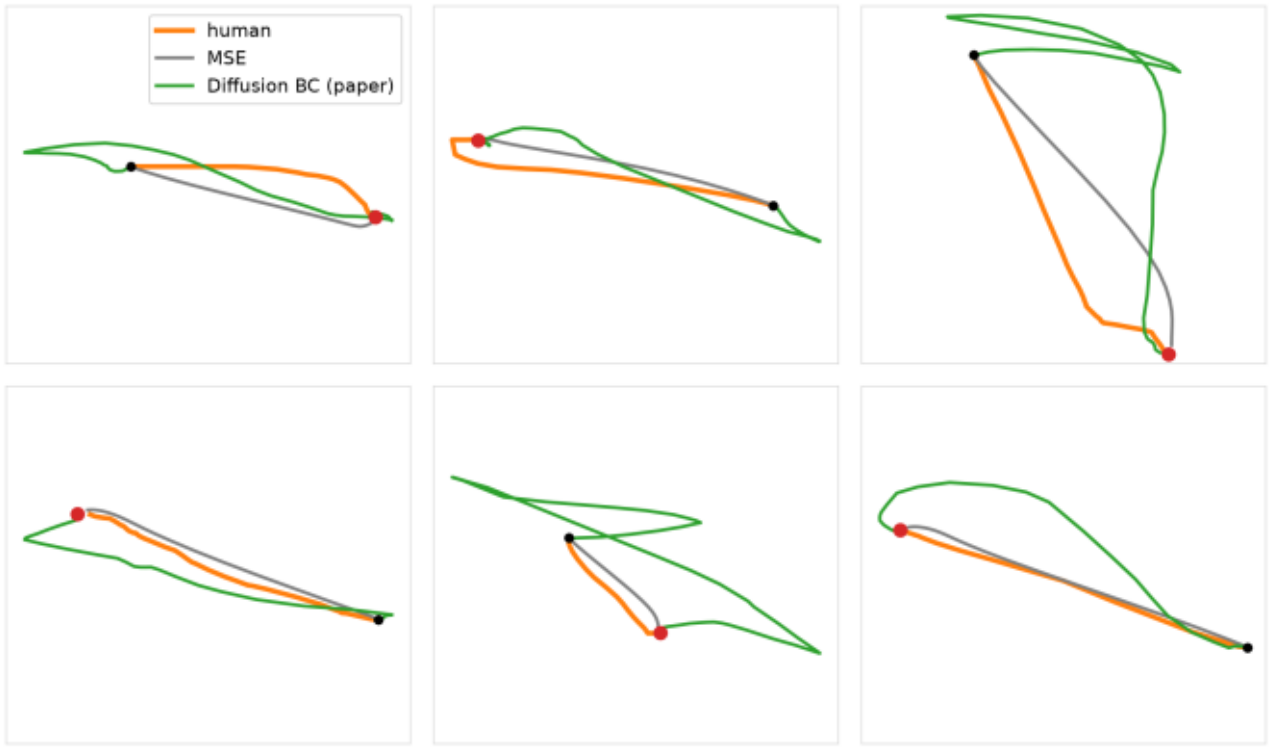

Fig. 1. Test movements (seed 0). Orange: the human; gray: MSE; green: Diffusion BC. Black dot: start; red dot: target.

Diffusion BC, the paper's sampler, reaches 98.7% of targets, has a peak speed close to people's (78.5 px per frame) and nearly the human speed profile. Its AUC of 0.905 is clearly lower than MSE's. This reproduces the main claim of [4] in our domain. Fig. 1 shows typical paths and Fig. 2 the mean speed profiles.

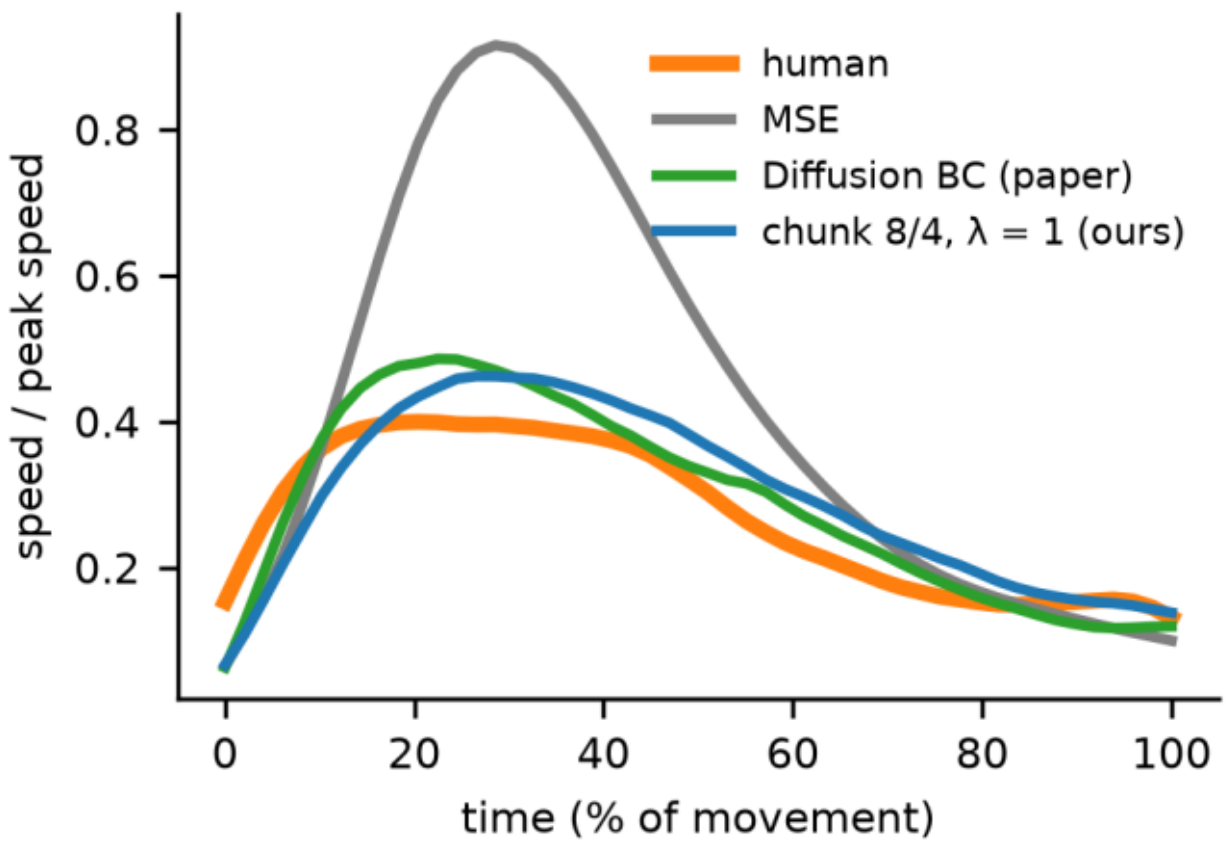

Fig. 2. Mean speed profile over a movement (test users, seed 0), each movement normalized by its own peak speed.

The diffusion policy has two visible flaws. It **jitters**: 1.72 reversals per movement against 0.34 for people (Fig. 3), and its paths are less straight (median 0.715). It also **starts badly** more often. After five frames (seed 0, test users), 26% of its movements point more than 90° away from the target, against 13% for people. Because the observation contains the last two moves, a bad first move is carried forward, which is the compounding-error problem of closed-loop BC [11].

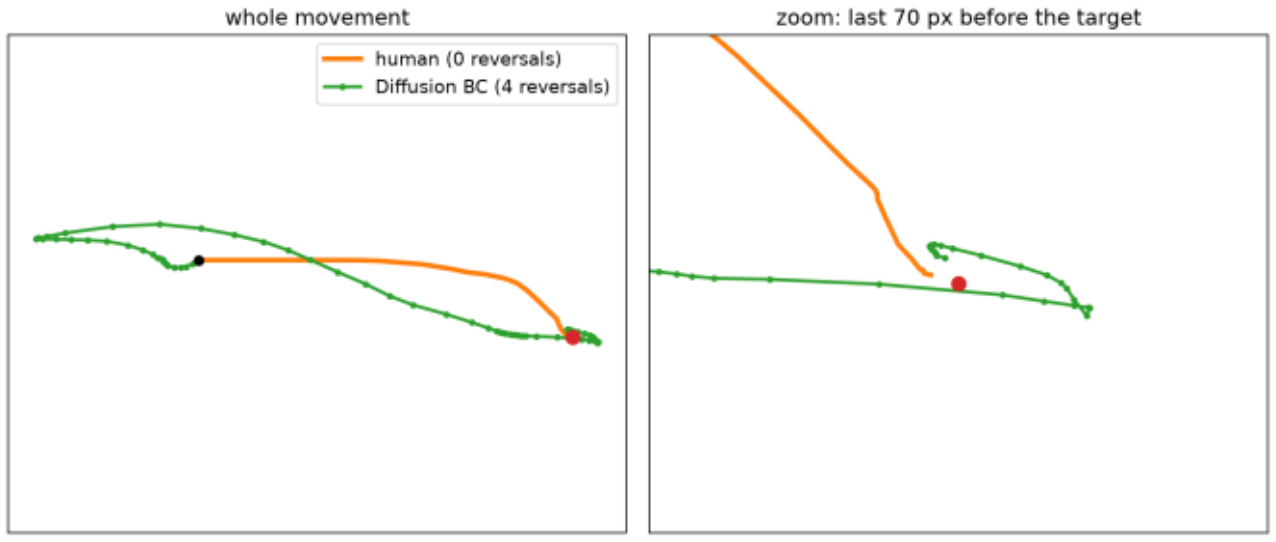

Fig. 3. Jitter. A test movement (seed 0) where Diffusion BC overshoots and reverses near the target.

The paper's Diffusion-X sampler did not help here. The extra noise-free steps pull each sample toward the most likely move, and near the target that move is tiny. So the cursor creeps: median duration 858 ms, arrival 92.6%, AUC 0.976. In the paper's tasks the most likely action is rarely “almost stop”, which may explain the difference.

## *B. The Clipped Sampler*

Without the clip, open-loop samples are too large: the mean absolute step per axis is 14.2 px per frame for the per-frame model and 43.9 px for the chunk model, against 9.3 px for people (validation observations, seed 0). With the clip they are 9.3 and 8.9 px. For the chunk model this is decisive: in closed loop (validation, seed 0) its arrival rate rises from 14.8% to 99.9%. For the per-frame model the action limit had hidden most of the problem. The clip still lowers reversals from 1.72 to 1.16 and the straightness distance from 0.184 to 0.127, with a small change in AUC ($0.905 \rightarrow 0.898$).

## *C. The Noise Knob and Goodhart's Law*

Fig. 4 shows the noise knob on the validation users. Lowering $\lambda$ removes the jitter almost completely. On the test users, per-frame reversals fall from 1.16 ($\lambda = 1$) to 0.35 ($\lambda = 0.25$, the human level) and 0.22 ($\lambda = 0$); straightness and duration distances also shrink. Judged by those statistics, $\lambda \approx 0.25$ would be the best method.

The detector disagrees. With less noise, movements become too straight, slower at their peak (60.5 px per frame at $\lambda = 0$) and smoother than people's, and the AUC rises from 0.898 to 0.945. Low noise concentrates samples near the most likely move. In [4], samplers that seek likely actions (Diffusion-X, Diffusion-KDE) raised task scores, although Diffusion-KDE lost diversity. For imitation in our setting, that loss of diversity cost more than it gained, as Diffusion-X also showed. Improving the statistic we first chose to measure jitter made the policy *less* human overall. This is why we did not select methods on any single statistic.

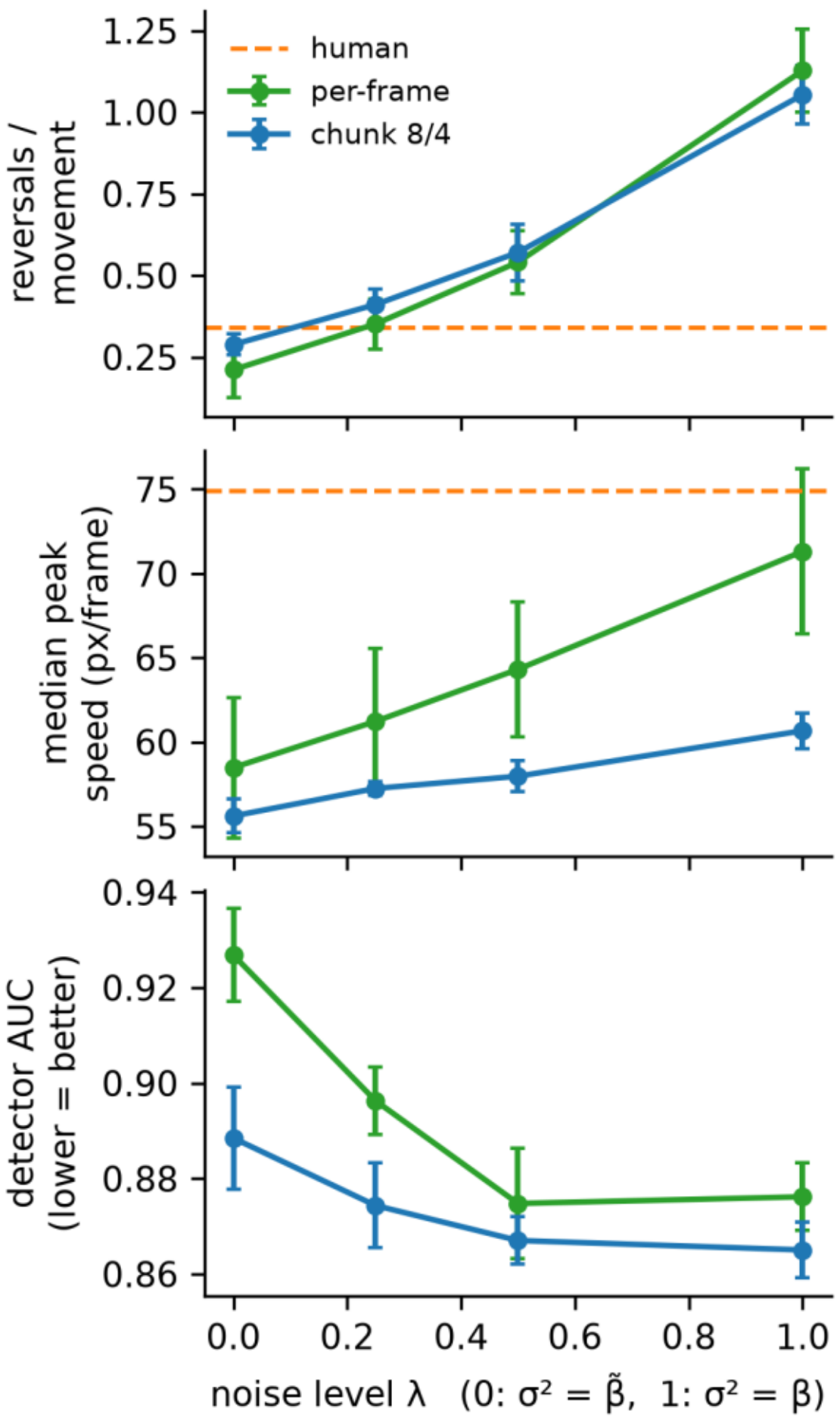

Fig. 4. The noise knob (validation users, mean ± std over 5 seeds). Less noise (left) removes reversals but lowers the peak speed and makes the AI easier to detect.

## *D. Action Chunking*

On average, at every noise level the chunk model is harder to detect than the per-frame model with the same $\lambda$ (Fig. 5; test AUC 0.889 vs 0.898 at $\lambda = 1$, 0.885 vs 0.898 at $\lambda = 0.5$, 0.898 vs 0.916 at $\lambda = 0.25$ and 0.915 vs 0.945 at $\lambda = 0$). The gap is consistent in every seed at $\lambda \leq 0.25$. At $\lambda = 1$ it is small (lower in 3 of 5 seeds) and about the size of the difference between independently retrained models. At $\lambda = 1$ chunking straightens paths (straightness distance $0.127 \rightarrow 0.049$) and improves the duration distribution ($146 \rightarrow 98$ ms). It also makes results far more stable across seeds: the standard deviation of the straightness distance drops from 0.040 to 0.005. Chunking alone does *not* remove the jitter ($1.16 \rightarrow 1.07$ reversals), and its fastest moves are too slow (62.3 px per frame).

How much of the plan to execute matters less than expected. Re-planning every frame (8/1) is worse and unstable (AUC $0.920 \pm 0.012$). At $\lambda = 0.25$, executing 4 or all 8 moves gives the same result (0.898 vs 0.899). With static targets a plan never goes out of date, so this task cannot reward re-planning.

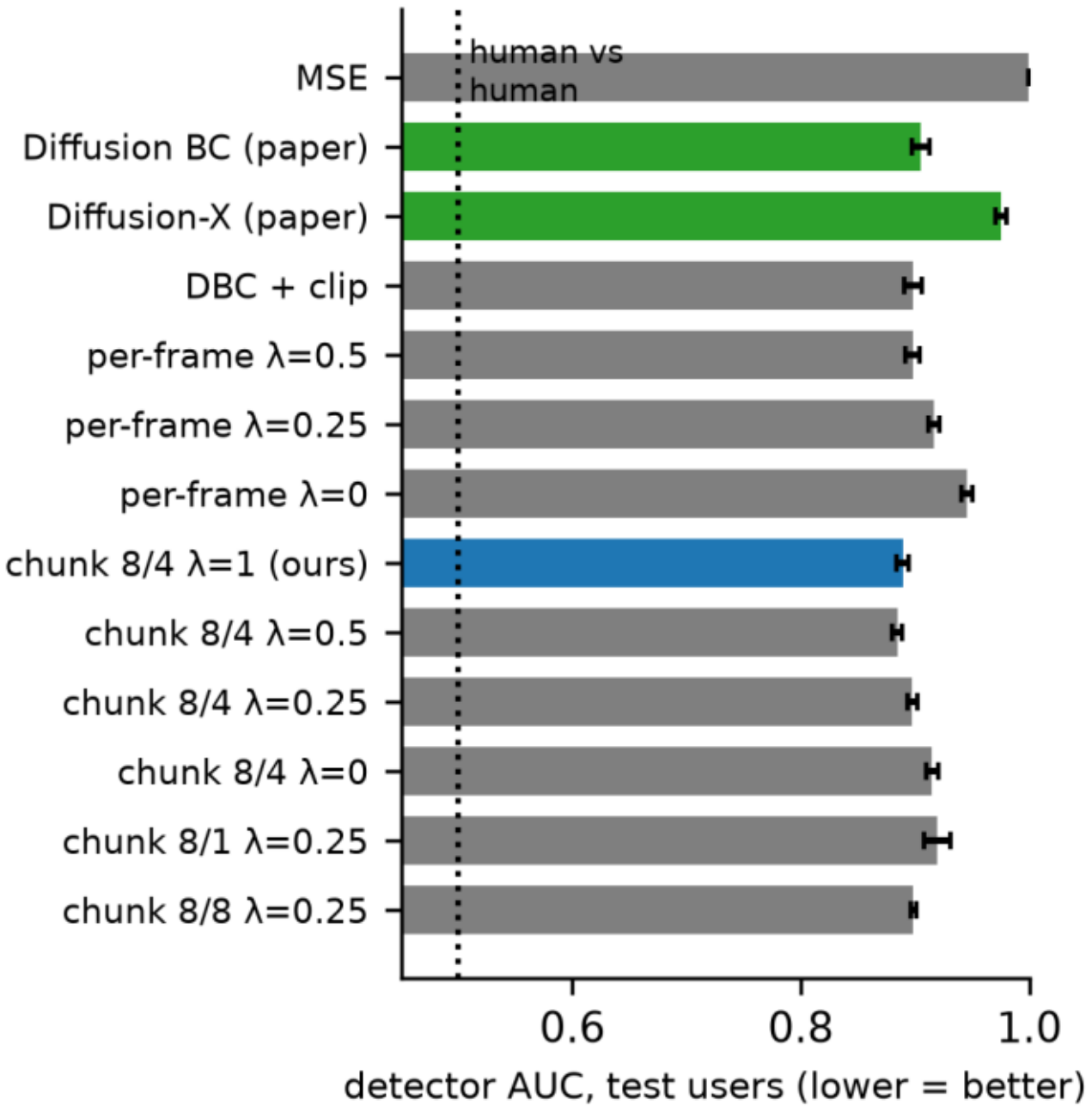

Fig. 5. Detector AUC on test users (mean ± std over 5 seeds). Green: the paper's samplers; blue: our selected method.

### *E. Final Method and Cost*

The rule fixed in advance selected **chunk 8/4 with $\lambda = 1$ and the clipped sampler** (validation AUC 0.865). On the test users it reaches AUC $0.889 \pm 0.005$ against $0.905 \pm 0.008$ for the paper's Diffusion BC, and it is lower in all five paired seeds. Most of that consistent gain comes from combining the clip with chunking; chunking alone adds about 0.01 at this noise level. The rule picked the second-best method on the test users. Chunk 8/4 with $\lambda = 0.5$ ($0.885 \pm 0.004$) was lower by about 0.005 in every seed, but the validation users could not separate the two (0.865 vs 0.867). Even so, every method remains easy to detect (AUC $\geq 0.88$ against 0.499 for human vs human).

Table II gives the cost of one decision on one CPU thread. All policies fit easily into the 16 ms frame budget. Because a chunk is used for four frames, the chunk policy costs 0.25 ms per frame, a quarter of the per-frame diffusion policy (1.02 ms).

TABLE II. COMPUTE COST PER DECISION (APPLE M4 CPU, 1 THREAD, BATCH 1)

| Policy | ms / call | ms / frame |
| --- | --- | --- |
| MSE | 0.011 | 0.011 |
| Diffusion BC ($T = 20$) | 1.02 | 1.02 |
| Diffusion-X ($T = 20 + 8$) | 1.32 | 1.32 |
| Chunk 8/4 ($T = 20$) | 1.01 | 0.25 |

## VII. DISCUSSION

### *A. Does the Finding Depend on the Noise Schedule?*

Our schedule differs from the paper's, so we repeated the noise comparison with two linear schedules (Table III; validation users, 3 seeds). The linear schedule stated in [4] ($\beta$ from $10^{-4}$ to 0.02 with $T = 20$) keeps 82% of the signal at its last step ($\bar{\alpha}_T \approx 0.82$). Sampling from pure noise then does not match training, and the policy fails in our implementation (54% arrival), so it cannot answer the question. A linear schedule that does reach noise ($\beta$ up to 0.4, $\bar{\alpha}_T \approx 0.009$) confirms the mechanism even more strongly. With $\sigma^2 = \beta$ it jitters heavily (3.4 reversals per movement) and arrives less often; with $\tilde{\beta}$ it is smooth (0.16 reversals). Re-injected noise is therefore a cause of jitter in both 20-step schedules that reach noise, whose average $\beta$ must be large to get there. The *best* noise level, however, depends on the schedule. Under the cosine schedule $\sigma^2 = \beta$ gives the lowest AUC (0.867), while under the linear one $\tilde{\beta}$ is better (0.943 vs 0.956). The noise level should be tuned together with the schedule, not taken as a fixed constant.

TABLE III. NOISE SCHEDULE CHECK (VALIDATION USERS, PER-FRAME MODEL RETRAINED FOR THIS CHECK, 3 SEEDS)

| Schedule, sampler | Arrive | Rev. | AUC ↓ |
| --- | --- | --- | --- |
| cosine, $\lambda=1$, no clip | 0.97 | 1.68 | 0.890 |
| cosine, $\lambda=1$, clip | 0.99 | 1.09 | 0.867 |
| cosine, $\lambda=0$, clip | 0.99 | 0.18 | 0.931 |
| linear 0.02, $\lambda=1$, no clip | 0.54 | 9.94 | 0.995 |
| linear 0.02, $\lambda=1$, clip | 0.54 | 9.84 | 0.994 |
| linear 0.02, $\lambda=0$, clip | 0.55 | 8.70 | 0.995 |
| linear 0.4, $\lambda=1$, no clip | 0.84 | 3.42 | 0.961 |
| linear 0.4, $\lambda=1$, clip | 0.84 | 3.44 | 0.956 |
| linear 0.4, $\lambda=0$, clip | 1.00 | 0.16 | 0.943 |

### *B. What Makes Movement Look Human?*

Three lessons stand out. First, the variety that diffusion keeps is valuable: MSE averages it away and is detected every time, and removing the sampler noise makes movement more MSE-like and easier to detect. Second, some “flaws” belong to human motion. People's paths are not perfectly straight and their speed varies, so a model that is too smooth stands out as much as one that jitters. Third, no single statistic is a safe target. Reversals, straightness and duration all improved as we lowered the noise, while the overall detectability got worse. A learned detector, used as a classifier two-sample test [9], gave a more honest judge, and choosing on validation users kept that judge from being tuned to the test set.

Action chunking helped in a different way from what we expected. We planned it to remove jitter, but it mainly made paths straighter, timing more human and results more stable across seeds. A sample of eight correlated moves shares one speed and one heading, so it cannot change its mind every frame.

The jitter, though, was mostly caused by the noise inside each sample, which chunking does not change.

### *C. Limitations*

- **One task, static targets.** Every movement goes to a fixed target. With static targets a plan never goes out of date, so the experiment cannot show the benefit of re-planning inside a chunk; moving targets would.
- **Schedule dependence.** The main results use the 20-step cosine schedule. The supplement repeats the noise comparison with the linear schedule stated in [4], but other step counts and schedules were not explored.
- **A small detector.** Our detector is a small MLP on 61 hand-made features. A sequence model trained on raw movements, like the CNN of [6], may separate AI from people more easily, so our AUC values are a lower bound on detectability.
- **Population, not individuals.** The policy imitates the pooled behavior of 88 users and sees only six numbers. It cannot reproduce one person's style, and the 10 px stopping rule hides the final homing phase of a movement.

### *D. Ethical Considerations*

Human-like movement generation is dual-use: the same model that makes a game bot believable could help a script evade bot detection. We therefore study both sides, evaluate only offline on a public research dataset, and report how a simple learned detector still separates every method from people. We do not deploy the policy on any third-party website or game.

## VIII. CONCLUSION

We re-implemented the diffusion behavior-cloning policy of Pearce *et al.* [4] on human mouse movement and confirmed its main result: diffusion imitates people far better than MSE regression. We traced the diffusion cursor's jitter mainly to the noise re-injected during sampling rather than to per-frame independence. We also showed that simply removing that noise makes movements less human, which a learned detector reveals while hand-picked statistics do not. Our final method, a clipped sampler with action chunking at the paper's noise level, was selected on validation users. On unseen test users it lowered the detector AUC from 0.905 to 0.889 in every seed and produced straighter, better-timed movements at a quarter of the compute per frame. Chunking's own share of that gain is small at the default noise level and clearer at low noise. The remaining gap to people (AUC about 0.89 against 0.50) shows that human-like movement is still an open problem, on both the spear side and the shield side.

## IX. FUTURE WORK

First, we plan a small browser game with moving targets (“clay-pigeon” style), where the AI plays in real time; this is where chunk re-planning (8/4 versus 8/8) should matter, and where per-decision cost (Table II) becomes a hard limit. Second, a user or style embedding in the observation would let the model imitate individuals instead of the population. Third, the detector could be used during training, as a critic that tunes $\lambda$ or the model itself, in the spirit of adversarial training; this needs care, because the same loop is how bots learn to evade detection. Finally, faster samplers such as DDIM [18] could cut the number of denoising steps for real-time use.

## ACKNOWLEDGMENT

We thank the authors of SapiMouse for releasing their data, and Pearce *et al.* for a clear and reproducible paper. All experiments were run on our own machine.